\pdfoutput=1
\documentclass[hidelinks]{article}

\usepackage{ArXiv_style}
\usepackage[numbers, compress]{natbib}
\usepackage[utf8]{inputenc} 
\usepackage[T1]{fontenc}    
\usepackage{hyperref}       
\usepackage{url}            
\usepackage{booktabs}       
\usepackage{amsfonts}       
\usepackage{nicefrac}       
\usepackage{microtype}      
\usepackage{xcolor}         

\usepackage{algorithm}
\usepackage{algpseudocodex}

\usepackage{url}
\usepackage[utf8]{inputenc}
\usepackage{graphicx}
\usepackage{subfigure}
\usepackage{mathtools}
\usepackage{amsfonts}
\usepackage{nicefrac}
\usepackage{multirow}
\usepackage{lstautogobble}  
\usepackage{amsmath,amssymb,amsthm}
\usepackage{mdframed}
\usepackage{textcmds}
\usepackage{xspace}
\usepackage{xcolor}
\usepackage{thmtools}
\usepackage{bm}
\usepackage{thm-restate}
\usepackage[inline]{enumitem}
\usepackage{physics}
\usepackage{booktabs} 
\usepackage{tikz}
\usepackage{circuitikz}
\usepackage{dsfont}
\usetikzlibrary{arrows.meta}
\usetikzlibrary{patterns.meta}
\usetikzlibrary{calc,shapes,backgrounds,fit,arrows,positioning,decorations.pathmorphing,patterns}

\definecolor{red_salsa}{HTML}{F94144}
\definecolor{orange_red}{HTML}{F3722C}
\definecolor{yellow_orange}{HTML}{F8961E}
\definecolor{mango_tango}{HTML}{F9844A}
\definecolor{maize_crayola}{HTML}{F9C74F}
\definecolor{pistachio}{HTML}{90BE6D}
\definecolor{jungle_green}{HTML}{43AA8B}
\definecolor{grassy_green}{HTML}{61b876}
\definecolor{steel_teal}{HTML}{4D908E}
\definecolor{queen_blue}{HTML}{577590}
\definecolor{celadon_blue}{HTML}{277DA1}

\definecolor{soft_white}{HTML}{F1F1F1}
\definecolor{softer_white}{HTML}{E5E5E5}
\definecolor{grey}{HTML}{A5A5A5}
\definecolor{dark_grey}{HTML}{8E8E8E}
\definecolor{soft_black}{HTML}{101010}
\definecolor{softer_black}{HTML}{2A2A2A}

\newcommand{\red}[1]{\textcolor{red_salsa}{#1}}

\newcommand{\blue}[1]{\textcolor{celadon_blue}{#1}}

\usepackage{inconsolata}

\renewcommand{\mathtt}[1]{\ensuremath{\text{\texttt{#1}}}}

\tikzset{
circnode/.style={
        fill=grey, align=center,
        fill opacity=0.25, text opacity=1,
        circle,
        minimum width=2.5em
    },
sqnode/.style={
        fill=grey,
        fill opacity=0.25, text opacity=1,
        rounded corners=0.25em,align=center,
        minimum width=2.5em, minimum height=2.5em
    },
regpath/.style={
-Triangle[round], draw=softer_black, ultra thick, rounded corners=0.25em
},
regline/.style={
        solid, draw=softer_black, ultra thick, rounded corners=0.25em, shorten <= 1mm, shorten >= 1mm
    },
thinpath/.style={
-Triangle[round], draw=softer_black, thick, rounded corners=0.25em
},
thinline/.style={
        solid, draw=softer_black, thick, rounded corners=0.25em, shorten <= 1mm, shorten >= 1mm
    },
between/.style args={#1 and #2}{
        at = ($(#1)!0.5!(#2)$)
    },
intersect/.style args={#1 and #2}{
        at = ($(#1|-#2)$)
    },
}

\tikzset{
    figpgms/.style={
            inner sep=0mm,
            minimum width=10mm,
            minimum height=10mm
        }
}

\tikzdeclarepattern{
    name=custom_line,
    parameters={
            \pgfkeysvalueof{/pgf/pattern keys/size},
            \pgfkeysvalueof{/pgf/pattern keys/angle},
            \pgfkeysvalueof{/pgf/pattern keys/line width},
        },
    bounding box={
            (0,-0.5*\pgfkeysvalueof{/pgf/pattern keys/line width}) and
            (\pgfkeysvalueof{/pgf/pattern keys/size},
            0.5*\pgfkeysvalueof{/pgf/pattern keys/line width})},
    tile size={(\pgfkeysvalueof{/pgf/pattern keys/size},
            \pgfkeysvalueof{/pgf/pattern keys/size})},
    tile transformation={rotate=\pgfkeysvalueof{/pgf/pattern keys/angle}},
    defaults={
            size/.initial=5pt,
            angle/.initial=90,
            line width/.initial=7pt,
            xshift/.initial=1.1*\n cm,
            distance/.initial=3pt,
        },
    code={
            \draw [line width=\pgfkeysvalueof{/pgf/pattern keys/line width}]
            (0,0) -- (\pgfkeysvalueof{/pgf/pattern keys/size},0);
        },
}

\theoremstyle{definition}
\newtheorem{theorem}{Theorem}[section]
\theoremstyle{definition}
\newtheorem{remark}{Remark}[section]
\theoremstyle{definition}
\newtheorem{definition}{Definition}[section]
\theoremstyle{definition}

\theoremstyle{definition}
\newtheorem{example}{Example}[section]
\theoremstyle{definition}

\theoremstyle{definition}

\newcommand{\diver}{\ensuremath{\mid\mid}}
\newcommand{\params}{\ensuremath{\boldsymbol{\lambda}}}

\newcommand{\viparams}{\ensuremath{\boldsymbol{\theta}}}

\renewcommand{\vector}[1]{\ensuremath{\boldsymbol{#1}}}
\newcommand{\diff}{\ensuremath{\ \mathrm{d}}}

\newcommand{\lang}{\ensuremath{L}\xspace}
\newcommand{\symbols}{\ensuremath{\mathcal{S}}\xspace}

\newcommand{\truths}{\ensuremath{\mathcal{T}}\xspace}
\newcommand{\interpretation}{\ensuremath{\omega}}
\newcommand{\interpretations}{\ensuremath{\Omega}}
\newcommand{\semantics}{\ensuremath{\mu}\xspace}
\newcommand{\sentence}{\ensuremath{\varphi}\xspace}

\renewcommand{\vector}[1]{\ensuremath{\boldsymbol{#1}}\xspace}

\declaretheoremstyle[%
    spaceabove=-6pt,%
    spacebelow=6pt,%
    headfont=\normalfont\itshape,%
    postheadspace=1em,%
    qed=\qedsymbol%
]{mystyle}

\newcommand{\Exp}[2]{\ensuremath{\mathbb{E}_{#1}\left[#2\right]}}

\DeclareMathSymbol{\shortminus}{\mathbin}{AMSa}{"39}

\renewcommand{\qq}[1]{``#1''}
\newcommand{\qqemph}[1]{\emph{``#1''}}

\newcommand{\iid}{i.i.d.\xspace}

\renewcommand{\accent}[1]{\textbf{#1}}
\newcommand{\ours}{FiNS\xspace}

\newcommand{\defcoleq}{\mathrel{\mathop:}=}

\usepackage[normalem]{ulem}

\title{Approximate Bayesian inference with \\ exchangeable distributions for neurosymbolic AI}

\author{%
  Lennert De Smet\\
  Department of Computer Science\\
  KU Leuven\\
  Leuven, Belgium \\
  \texttt{lennert.desmet@kuleuven.be} \\
}

\begin{document}

\maketitle

\begin{abstract}
    Approximate Bayesian inference has driven significant advances in probabilistic machine learning at the basis of modern generative modelling.
    However, many successful Bayesian methods, such as variational inference or sequential Monte Carlo, often struggle in discrete domains with complex structure.
    In particular, their application to the challenges of neurosymbolic AI, i.e. learning and reasoning under uncertainty, is largely unexplored.
    Exploring the potential and opportunities of approximate Bayesian inference for neurosymbolic AI forms our three main contributions.
    First, the introduction of \ours,
    a principled and general-purpose approach to learning and reasoning at scale that maintains statistical guarantees at test time.
    Second, a theoretical understanding of what properties a reasonable approximation to a neurosymbolic problem should have and how to practically enforce these properties in \ours.
    Third, an empirical evaluation showing that \ours reaches state-of-the-art performance on large neurosymbolic benchmarks at a favourable computational cost.
    The validation confirms \ours provides approximations with symbolic properties such as consistency with background knowledge and generalisation from smaller to larger domains.
\end{abstract}


\section{Introduction}

Bayesian inference provides a wide range of tools to deal with uncertainty that have driven progress in probabilistic machine learning~\cite{murphy2022probabilistic} and probabilistic programming~\cite{carpenter2017stan,cusumano2019gen,fjelde2025turing}.
These tools have been extended to deal with deep generative distributions modelling high-dimensional data~\cite{sohl2015deep, tran2017deep, bingham2019pyro} to great effect;
image generation~\cite{song2020score}, audio generation~\cite{leng2022binauralgrad}, and now world models~\cite{hafner2025mastering} all utilise Bayesian inference to some degree, mainly approximate Bayesian inference.
Taking a Bayesian perspective is more than positing everything is a random variable that has to be dealt with according to probability theory.
It can be a principled and pragmatic approach to statistical modelling that aims to balance the need for statistical rigour with the need for computational tractability.

Approximate Bayesian inference struggles in structured and discrete domains.
Its successes are mostly apparent in continuous domains where the target probability distribution provides dense information, e.g. gradient-based Hamiltonian Monte Carlo~\cite{duane1987hybrid,neal2011mcmc} (HMC) or optimisation-based variational inference~\cite{peterson1987mean,jordan1999introduction} (VI).
If information becomes sparse or even discontinuous, then Bayesian methods struggle to provide reasonable approximations at scale.
Such sparsity is characteristic for many problems that involve reasoning or any other type of structured prediction, especially over discrete domains.
More generally, neurosymbolic problems that involve learning and reasoning under uncertainty seem to be a particularly challenging area for approximate Bayesian inference.
Inference and learning in such problems is computationally hard~\cite{roth1996hardness,maene2024hardness}, but approximate Bayesian inference has a history of providing reasonable approximations to hard inference problems through algorithmic advances~\cite{foreman2013emcee,blei2017variational}.

As an example, consider an autonomous driving agent asked for its next action.
The agent is provided with uncertain information from its imperfect sensors and so its predicted actions are also inherently uncertain.
Uncertainty is not problematic as long as probability is only placed on actions satisfying the laws of traffic.
The traffic law is a hard constraint, either an action is legal or it is not.
It is also sparse as only a few of the many possible prior actions might be legal.
Such problems of updating a neural prior (actions) based on structured and sparse observations (traffic law) are of interest.

Hence, this paper explores an initial effort to adapt the success of approximate Bayesian inference to learning and reasoning under uncertainty.
Specifically, we contribute the following.
\begin{enumerate*}[label=\textbf{(C\arabic*)}]
    \item A scalable and general-purpose method, called \ours, that adapts VI to the challenges of posterior inference over neurosymbolic problems (Section~\ref{sec:challenges}) and provides approximations consistent with symbolic constraints (Section~\ref{sec:consistency-intervenability}).
    \label{contribution1}
    \item A theoretical framework for designing approximations that can generalise from smaller to larger domains (Section~\ref{sec:generalisation}).
    \label{contribution2}
    \item An empirical validation that \ours indeed provides consistent approximations and can zero-shot generalise what it learns on small domains to larger domains.
    \label{contribution3}
\end{enumerate*}
The validation shows \ours balances efficiency versus performance better than problem-specific solutions and reaches state-of-the-art accuracy.
\ours is ground in statistical principles and evaluates positively in terms of scalability, consistency and generalisation on a range of neurosymbolic problems (Section~\ref{sec:experiments}).
In a broader context, it is a step towards extending the inference boundaries of highly-structured universal probabilistic programs~\citep{goodman2008church}.


\section{Preliminaries}
\label{sec:prelims}

\subsection{Variational inference casts Bayesian inference as optimisation}
\label{subsec:vi-bayesian-optimisation}

Bayesian inference takes a prior distribution $p(\vector{X})$ over a random vector $\vector{X} = \left(X_1, \dots, X_n\right)$ together with instances $\vector{o}$ of a random vector $\vector{O}$ of observations and aims to compute the posterior distribution $p(\vector{X} \mid \vector{O} = \vector{o})$.
Via Bayes' rule, one finds that
\begin{align}
    p(\vector{X} \mid \vector{O} = \vector{o})
    =
    \frac{
        p(\vector{O} = \vector{o} \mid \vector{X}) p(\vector{X})
    }{
        p(\vector{O} = \vector{o})
    },
\end{align}
where it is assumed that the \emph{likelihood} $p(\vector{O} \mid \vector{X})$ and \emph{prior} $p(\vector{X})$ are easy to evaluate.
Even then, the observation probability $p(\vector{O} = \vector{o})$ in the denominator generally becomes intractable.

Variational inference~\citep{jordan1999introduction} (VI) avoids computing $p(\vector{O})$ by directly fitting a parametrised family of distributions $q_{\viparams}(\vector{X})$ to $p(\vector{X} \mid \vector{O})$.
This family is called the \emph{variational family} and its elements \emph{variational distributions}.
A variational distribution is fit to the posterior by minimising a statistical divergence.
The most common divergence is the Kullback-Leibler (\texttt{KL}) divergence and minimising
$
    \texttt{KL}(q_{\viparams}(\vector{X}) \diver p(\vector{X} \mid \vector{O}))
$
is equivalent to minimising the negated evidence lower bound (ELBO)
\begin{align}
    \texttt{KL}\left(
    q_{\viparams}(\vector{X}) \diver p(\vector{X})
    \right)
    -
    \Exp{
        q_{\viparams}(\vector{X})
    }{
        \log\left(
        p(\vector{O} \mid \vector{X})
        \right)
    }
    .
\end{align}
The choice of variational family trades off between computational efficiency and approximation quality.
Some choices, such as the mean-field family
$q_{\viparams}(\vector{X}) = \prod_{i = 1}^n q_{\viparams}(X_i)$,
can allow for exact computation
and differentiation of the ELBO depending on the form of the likelihood and prior.
This analytic tractability does come at the cost of expressivity as the mean-field family is often too restrictive to capture the true posterior distribution.
Alternatively, expressive variational distributions can be fit using black-box variational inference (BBVI)~\cite{ranganath2014black} at the cost of computational efficiency.


\subsection{Neurosymbolic AI combines learning and reasoning}
\label{subsec:nesy-is-logic-neural}

Neurosymbolic AI combines probabilistic machine learning with symbolic computation into models that learn to predict concepts from data and symbolically reason under uncertainty~\cite{garcez2023neurosymbolic,marra2024statistical}.
Symbolic is used in the general sense of formal languages with well-defined semantics.
Formal languages, say programs, represent knowledge in the form of structured sentences and can evaluate sentences in accordance with their semantics.
Such semantic evaluations are represented in modern neurosymbolic models by structured computational graphs~\citep{darwiche2002knowledge,wang2024compositional}.
Hence, neurosymbolic models can be seen as programmable computational graphs that perform both neural and symbolic computation (Figure~\ref{fig:propositional-example}).

A formal system consists of a language with a coherent syntax and semantics.
Direct examples are logical languages such as first-order logic~\citep{barwise1977introduction}, but formal systems also include many programming languages.
For instance, the language Lean~\cite{moura2021lean} for expressing and proving mathematical theorems, but also more general-purpose languages, such as Python or Haskell~\citep{van1995python,faxen2002static}.
Even certain fragments of natural language can be considered formal systems~\citep{montague1973proper}.
In these broader systems, \qq{semantics} define how a program executes given a specific state or set of inputs.
Such general formal systems are considered in this work to align with recent efforts to define neurosymbolic AI in a broad sense~\citep{de2025defining}.

We abstract both logical evaluation and programmatic execution into a unified mathematical notation.
A language \lang is a set of sentences, e.g. logical formulas or program scripts, formed with a set of symbols \symbols according to a well-defined syntax.
Symbols are given meaning by an interpretation $\interpretation: \symbols \to \truths$ that assigns a specific \emph{semantic value} to each symbol from a target space $\truths \subseteq \mathbb{R}^{+}$
.
For instance, an interpretation could assign truth values to logical propositions or concrete values to the input variables of a Python program.
The set $\truths^{\symbols}$ of all possible interpretations is denoted by $\interpretations$.

Interpretations of symbols form the basis of the semantics of the language.
They determine a meaning for each symbol in the language that induces the meaning of more complex sentences.
Formally, a semantics is defined as a function $\semantics: \lang \times \interpretations \to \truths$ that outputs a semantic value for a given sentence under a specific interpretation.
While \semantics is often defined inductively on the structure of the sentence, such as resolving logical connectives or executing a sequence of code, it acts mathematically as a fixed evaluation mapping
(Example~\ref{ex:propositional}).


\begin{example}
    \label{ex:propositional}
    Propositional sentences are formed by combining propositional symbols, such as \texttt{column\_unique} (\texttt{cu}) or \texttt{row\_unique} (\texttt{ru}) in a sudoku puzzle, using logical connectives like $\land$ (and) and $\lor$ (or).
    The Boolean semantics $\semantics_B$ of propositional logic sentences is determined by a Boolean interpretation $\interpretation: \left\{\texttt{cu}, \texttt{ru}\right\} \to \left\{\texttt{true}, \texttt{false}\right\}$ of the propositions.
    If $\interpretation(\texttt{cu})$ is \texttt{true} and $\interpretation(\texttt{ru})$ is \texttt{false}, then
    $\semantics_B(\texttt{cu} \land \texttt{ru}, \interpretation)$ is \texttt{false} while
    $\semantics_B(\texttt{cu} \lor \texttt{ru}, \interpretation)$ is \texttt{true}.
    A simple propositional neurosymbolic model can predict probabilities $p_{\texttt{cu}}$ and $p_{\texttt{ru}}$
    for the propositions \texttt{cu} and \texttt{ru} and use a symbolic computational graph to compute the probability of more complex sentences (Figure~\ref{fig:propositional-example}).
    \begin{figure}
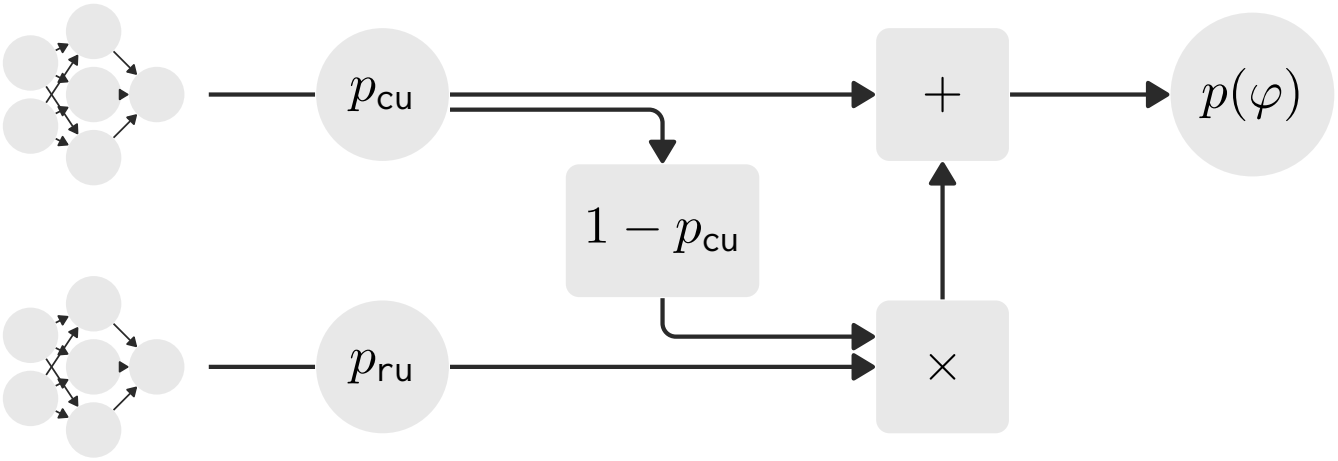

        \centering
        \begin{tikzpicture}
    \node[] (net1) {\resizebox{0.075\linewidth}{!}{\input{tikz/network}}};
    \node[below=1em of net1.south] (net2) {\resizebox{0.075\linewidth}{!}{\input{tikz/network}}};

    \node[circnode, right=2em of net1] (phc) {$p_{\texttt{cu}}$};
    \node[circnode, right=2em of net2] (php) {$p_{\texttt{ru}}$};

    \node[between=phc and php] (mid) {};

    \node[sqnode, anchor=west, right=8em of phc] (plus) {$+$};
    \node[sqnode, anchor=west, right=8em of php] (prod) {$\times$};

    \node[between=phc and plus] (mid2) {};

    \node[sqnode] at (mid2 |- mid) (nphc) {$1 - p_{\texttt{cu}}$};

    \node[circnode, right=3em of plus.east] (out) {$p(\sentence)$};

    \draw[thinpath] (phc.east) -- (plus.west);
    \draw[thinpath] (php.east) -- (prod.west);
    \draw[thinpath] ([yshift=-1mm]phc.east) -| (nphc.north);
    \draw[thinpath] (nphc.south) |- ([yshift=2mm]prod.west);
    \draw[thinpath] (prod.north) -- (plus.south);
    \draw[thinpath] (plus.east) -- ([xshift=3em]plus.east);

    \draw[thinline, shorten <= 0mm, shorten >= 0mm] (net1) -- (phc);
    \draw[thinline, shorten <= 0mm, shorten >= 0mm] (net2) -- (php);
\end{tikzpicture}
        \caption{The computational graph of the probability of the sentence \texttt{column\_unique} $\lor$ \texttt{row\_unique}.
            The probabilities $p_{\texttt{cu}}$ and $p_{\texttt{ru}}$ of the leaf nodes are predicted by a neural network while the probability of the root node $p(\sentence)$ is computed by the symbolic (algebraic) computational graph.}
        \label{fig:propositional-example}
    \end{figure}
\end{example}

\section{Probabilistic neurosymbolic computation as Bayesian inference}
\label{sec:prob-inf-is-bayesian}

A probabilistic neurosymbolic model takes a formal system $(\lang, \semantics)$ and a probability distribution $p_{\params}(\interpretation)$ parametrised by \params\xspace to perform probabilistic inference over (unnormalised) joint distributions $p_{\params}^{\semantics}(\interpretation, \sentence) \defcoleq \semantics(\sentence, \interpretation)
    p_{\params}(\interpretation)$ of interpretations $\interpretation$ and the semantic values of a sentence \sentence of \lang.
One such type of inference is computing the posterior distribution $p_{\params}^{\semantics}(\interpretation \mid \sentence)$ over interpretations given some observed sentences.
That is, computing the distribution over symbol interpretations that are consistent with the observed sentences.
The distribution $p_{\params}^{\semantics}(\interpretation \mid \sentence)$ will be called the \emph{neurosymbolic posterior} because it is the result of combining a neural prior $p_{\params}(\interpretation)$ and a symbolic likelihood $\semantics(\sentence, \interpretation)$.

Neurosymbolic posteriors are central to neurosymbolic AI.
Existing neurosymbolic models often learn the parameters $\params$ of $p_{\params}(\interpretation)$ by maximising the marginal likelihood
$
    p^{\semantics}_{\params}(\sentence)
    =
    \int_{\interpretations}
    \semantics(\sentence, \interpretation)
    p_{\params}(\interpretation)
    \diff \interpretation
$~\cite{xu2018semantic,manhaeve2018deepproblog, li2023scallop}.
While this approach allows for learning through distant supervision, the resulting optimised $p_{\params}(\interpretation)$ does not have the same interpretation as the posterior $p_{\params}^{\semantics}(\interpretation \mid \sentence)$ of predicting interpretations $\interpretation$ consistent with the sentence \sentence.
Additionally, it can cause reasoning shortcuts~\cite{marconato2023not}, because it leads to assigning high probability to a limited set of interpretations.
This ambiguity is better captured by a Bayesian approach that models a distribution over valid interpretations subject to prior uncertainty~\citep{ahmed2022semantic,marconato2024bears}.
Consequently, probabilistic neurosymbolic models should focus on computing $p_{\params}^{\semantics}(\interpretation \mid \sentence) \propto \semantics(\sentence, \interpretation) p_{\params}(\interpretation)$ based on an explicit prior uncertainty $p_{\params}(\interpretation)$ and a likelihood $p^{\semantics}(\sentence \mid \interpretation) = \semantics(\sentence, \interpretation)$ that encodes the semantics of the observed sentences.

Prior and semantics determine the probabilistic dependencies.
The prior $p_{\params}(\interpretation)$ encodes the dependencies between symbols before demanding any consistency with an observed sentence.
It is often assumed to factorise over symbols~\citep{chavira2008probabilistic} for tractability, but with consequences for expressivity~\citep{van2024independence}.
Even if the prior factorises fully over symbols, the neurosymbolic posterior need not do so as the semantics $\semantics$ may introduce dependencies between symbols.
In fact, even simple priors and sentences can lead to complex neurosymbolic posteriors.

\begin{example}
    \label{ex:dependent-posterior}
    Consider a logical language with symbols \texttt{a}, \texttt{b} and $\leftrightarrow$, and Boolean semantics $\semantics_B$ that map to $\truths = \left\{0, 1\right\}$.
    The sentence $\mathtt{a} \leftrightarrow \mathtt{b}$ is Boolean satisfied if and only if $\interpretation(\mathtt{a}) = \interpretation(\mathtt{b})$.
    If \texttt{a} and \texttt{b} are assumed independent and uniform, i.e.
    $p_{\params}(\mathtt{a}, \mathtt{b}) = p_{\params}(\mathtt{a}) \cdot p_{\params}(\mathtt{b})$
    and
    $p_{\params}(\mathtt{a}) = p_{\params}(\mathtt{b}) = 0.5$,
    then the neurosymbolic posterior $p_{\params}^{\semantics_B}(\mathtt{a}, \mathtt{b} \mid \mathtt{a} \leftrightarrow \mathtt{b})$ does not factorise.
    Indeed, it assigns probability $0.5$ to the two interpretations where \texttt{a} and \texttt{b} have the same truth value and $0$ otherwise.
\end{example}

\subsection{Neurosymbolic posteriors challenge Bayesian inference}
\label{sec:challenges}

The complexity of computing neurosymbolic posteriors motivates the use of approximate Bayesian inference.
Neurosymbolic posteriors will often have dependent variables due to sentences \sentence that involve many variables (Example~\ref{ex:dependent-posterior}).
Such dependencies challenge exact inference methods in neurosymbolic AI, because they generally rely on compiling into a compact representation where inference is, ideally, linear in the size of the representation~\citep{darwiche2002knowledge,vergari2021compositional}.
The size of the representation is itself, unfortunately, exponential in the treewidth of the dependency graph of the posterior~\cite{amarilli2020connecting}, which can roughly be interpreted as the maximum number of variables dependent on each other.
Hence, any exact representation of the neurosymbolic posterior is infeasible for large problems.
The same complexity issues apply to more general exact probabilistic inference methods outside of neurosymbolic AI~\cite{zhang1994simple,dechter1998bucket}.
While it is possible to use exact inference in an approximate representation, it is not clear how to automatically construct a reasonable approximate representation for a given neurosymbolic posterior.
Conversely, approximate inference methods in the exact neurosymbolic model are tailored to optimising $p_{\params}^{\semantics}(\sentence)$ instead of aiming for the posterior $p_{\params}^{\semantics}(\interpretation \mid \sentence)$.
As a result, it merits exploring approximate Bayesian inference for neurosymbolic posteriors.



Variational inference with neurally parametrised distributions can capture posterior dependencies.
The exponential scaling of exact representations of neurosymbolic posteriors motivates using neural networks as expressive approximators.
Indeed, neural nets try to learn to disentangle dependencies in their high-dimensional parameter spaces~\citep{bengio2013representation,lin2017does}.
Applying neural approximations to Bayesian inference leads us to explore deep variational inference~\citep{zhang2018advances} for neurosymbolic posterior inference.
The following paragraphs highlight the problems of applying VI and present potential solutions.


If $p_{\params}^{\semantics}(\interpretation \mid \sentence)$ is the target of a variational approximation $q_{\viparams}(\interpretation)$, then neurosymbolic posterior computation is equivalent to minimising the negated ELBO
\begin{align}
    \label{eq:nelbo}
    \texttt{KL}\left(
    q_{\viparams}(\interpretation) \diver p_{\params}(\interpretation)
    \right)
    -
    \blue{
        \Exp{
            q_{\viparams}(\interpretation)
        }{
            \log \semantics(\sentence, \interpretation)
        },
    }
\end{align}
which can be extended to allow for optimising the prior with respect to $\params$ as well as a generative component (\autoref{app:full-nelbo}).
\textbf{Optimisation of Equation~\ref{eq:nelbo} introduces three important problems.}
\begin{enumerate*}[label=\textbf{(P\arabic*)}]
    \item The \blue{expectation of the semantics over interpretations} is intractable due to the size of the domain $\interpretations = \truths^{\symbols}$ and the fact that $\semantics(\sentence, \cdot)$ generally does not decompose over symbols.\label{challenge1}
    \item The sparse semantics $\semantics$ of hard constraints cause collapsing estimates that can prevent successful optimisation.
    For instance, Boolean semantics only return 1 for an often limited number of satisfying interpretations and 0 otherwise.\label{challenge2}
    \item The variational distributions $q_{\viparams}$ should be suited to the neurosymbolic context.\label{challenge3}
\end{enumerate*}



\paragraph{Problem~\ref{challenge1} is mitigated by applying black-box variational inference (BBVI).}
BBVI uses Monte Carlo sampling and black-box gradient estimators to approximate the intractable $\Exp{q_{\viparams}(\interpretation)}{\log \semantics(\sentence, \interpretation)}$ and its gradients.
The choice of gradient estimator is crucial to the success of BBVI.
We use either REINFORCE with a leave-one-out baseline~\cite{kool2019buy} or Rao-Blackwellised~\cite{radhakrishna1945information,casella1996rao} estimators derived from the CatLog-derivative trick~\cite{de2023differentiable} for their state-of-the-art performance.



\paragraph{Problem~\ref{challenge2} is resolved through asymptotic relaxations of the semantics.}
When direct optimisation fails, relaxations of the semantics can be used as a surrogate objective.
Ideally, any relaxation $\semantics_{\text{r}}$ should at least match $\semantics$ in expectation, i.e.
$
    \label{eq:consistency}
    \Exp{
        p_{\params}(\interpretation)}{
        \semantics(\sentence, \interpretation)
    }
    =
    \Exp{
        p_{\params}(\interpretation)}{
        \semantics_{\text{r}}(\sentence, \interpretation)
    },
$
as a sufficient condition to have the resulting relaxed negated ELBO
\begin{align}
\label{eq:relaxed-nelbo}
\texttt{KL}\left(
    q_{\viparams}(\interpretation) \diver p_{\params}(\interpretation)
\right) 
-
\Exp{
    q_{\viparams}(\interpretation)
}{
    \log \semantics_{\text{r}}(\sentence, \interpretation)
}
\end{align}
be an upper bound of
$
-\log \Exp{
    p_{\params}(\interpretation)
}{
    \semantics(\sentence, \interpretation)
}
$
.
For general programs, we use the algorithmic relaxations of~\citet{petersen2021learning} that asymptotically converge to the true semantics.
For logical languages with Boolean semantics, we introduce a simple inductive relaxation with a similar asymptotic guarantee as follows.

Assume without loss of generality that the sentence \sentence is in conjunctive normal form (CNF)~\citep{tseitin1983complexity}, i.e.
$
    \sentence
    \leftrightarrow
    \bigwedge_{i=1}^n
    \bigvee_{j=1}^{m_i} l_{ij},
$
where each $l_{ij}$ is a literal.
Then, we relax the semantics of literals $\semantics_r(l_{ij}, \interpretation)$ to $\varepsilon$ if $\semantics(l_{ij}, \interpretation) = 0$ and $1 - \varepsilon$ otherwise, for $0 < \varepsilon < 0.5$.
These relaxations inductively propagate to yield the relaxed semantics of the sentence \sentence as
$
    \semantics_{r}(
    \sentence,
    \interpretation
    ) 
    =
    \bigotimes_{i=1}^n
    \bigoplus_{j=1}^{m_i}
    \semantics_{r}(
    l_{ij},
    \interpretation
    ),
$
where $\oplus$ and $\otimes$ are the algebraic operations of the product algebra~\citep{hajek1996complete} on $[0, 1]$ (\autoref{app:relaxations}).
The relaxed semantics $\semantics_r$ converge to $\semantics$ when $\varepsilon \to 0$ by construction, which
however only ensure a negated ELBO that upper bounds
$
-\log \Exp{
    p_{\params}(\interpretation)
}{
    \semantics(\sentence, \interpretation)
}
$ in the limit of $\varepsilon \to 0$.
This shortcoming is addressed jointly with the lack of guarantees of deep VI with respect to the true posterior $p_{\params}^{\semantics}(\interpretation \mid \sentence)$ (Section~\ref{sec:consistency-intervenability}).

\paragraph{Problem~\ref{challenge3} on suitable variational distributions will be discussed in the next sections.}
Suitability will be assessed by the ability to emulate two key properties of symbolic computation; consistency with constraints and generalisation from smaller to larger domains.

\subsection{Desirable symbolic properties of neural approximations}
\label{sec:desiderata}

One might argue that a neural approximation of a neurosymbolic posterior defeats the purpose of incorporating symbols in the first place.
Indeed, \emph{symbolic computation comes with a number of benefits that are lost when implicitly encoded in the weights of a neural network}.
\begin{enumerate*}[label=\textbf{(\roman*)}]
    \item It guarantees that the output is consistent with the semantics and knowledge, and
          \label{prop:consistency}
    \item it provides relational capabilities that enable generalisation to unseen domains.
          \label{prop:relational}
\end{enumerate*}
For instance, not any neural network trained to predict the shortest path on a $12 \times 12$ grid can correctly predict shortest paths on a $30 \times 30$ grid (Property~\ref{prop:relational}).
Moreover, deep VI does not provide guarantees of convergence to $p_{\params}^{\semantics}(\interpretation \mid \sentence)$ (Property~\ref{prop:consistency}).

\subsubsection{Consistent posterior approximations}
\label{sec:consistency-intervenability}

Statistical machine learning has shifted to learning proposals for estimation~\cite{salimans2015markov}.
Statistical estimation via importance sampling~\cite{veach1995optimally,owen2000safe}, Markov Chain Monte Carlo (MCMC)~\cite{metropolis1953equation,geyer1992practical} or sequential Monte Carlo (SMC)~\cite{gordon1993novel} provide statistical guarantees with respect to a target distribution, but they often suffer
when the proposal distribution is far from the target~\cite{arregui2019generalized,rabinovich2020function}.
Hence, modern statistical machine learning opts to learn a reasonable parametrised proposal distribution from available data through maximum likelihood estimation (MLE) or by using VI~\cite{jerfel2021variational}.

Consistency (Property~\ref{prop:consistency}) can be achieved by following statistical machine learning.
Consistency is not guaranteed for the variational approximation $q_{\viparams}(\interpretation)$.
Even more, a relaxed ELBO for $q_{\viparams}(\interpretation)$ (Equation~\ref{eq:relaxed-nelbo}) might not lower bound the observational log-likelihood.
However, $q_{\viparams}(\interpretation)$ should still be a reasonable proposal for statistical estimation, such as self-normalised importance sampling (SNIS)~\citep{geweke1989bayesian,owen2013monte}.
SNIS is a one-step estimation technique that delivers consistent estimates of
$
    \Exp{
        p(\boldsymbol{X})
    }{
        f(\boldsymbol{X})
    }
$
when only the unnormalised target
$
    \tilde{p}(\boldsymbol{X})
$
and a proposal distribution
$q(\boldsymbol{X})$
are available.
It estimates expectations by
\begin{align}
    \Exp{
        p(\boldsymbol{X})
    }{
        f(\boldsymbol{X})
    }
    \approx
    \sum_{n=1}^{N}
    \frac{
        w_n \cdot f\left(\boldsymbol{x}^{(n)}\right)
    }{
        \sum_{j=1}^{N} w_j
    },
    \quad
    \text{where}
    \quad
    w_n = \frac{\tilde{p}\left(\boldsymbol{x}^{(n)}\right)}{q\left(\boldsymbol{x}^{(n)}\right)}
    \quad
    \text{and}
    \quad
    \boldsymbol{x}^{(n)} \sim q(\boldsymbol{X}).
\end{align}
Put differently, SNIS estimates are based on the approximation
\begin{align}
    p(\boldsymbol{X})
    \approx
    \sum_{n=1}^{N}
    \frac{w_n}{\sum_{j=1}^{N} w_j}
    \delta\left(\boldsymbol{X} - \boldsymbol{x}^{(n)}\right),
\end{align}
with $\delta$ the Dirac-delta distribution~\citep{schwartz1957theorie}.
The neurosymbolic posterior $p^{\semantics}_{\params}(\interpretation \mid \sentence)$ only provides unnormalised information via
$
    p^{\semantics}_{\params}(\interpretation \mid \sentence)
    \propto
    \semantics(\sentence, \interpretation)
    p_{\params}(\interpretation)
$
and hence admits the SNIS approximation for samples $\interpretation^{(n)} \sim q_{\viparams}(\interpretation)$
\begin{align}
    \label{eq:snis}
    p^{\semantics}_{\params}(\interpretation \mid \sentence)
    \approx
    \sum_{n=1}^{N}
    \frac{w_n}{\sum_{j=1}^{N} w_j}
    \delta\left(\interpretation - \interpretation^{(n)}\right),
    \quad
    \text{where}
    \quad
    w_n
    =
    \frac{
        \semantics\left(\sentence, \interpretation^{(n)}\right)
        p_{\params}\left(\interpretation^{(n)}\right)
    }{
        q_{\viparams}\left(\interpretation^{(n)}\right)
    }
    .
\end{align}
This approximation weighs samples according to their consistency with \sentence.
In particular, \textbf{it assigns zero weight to any interpretation that is inconsistent with \sentence}, because then $w_n \propto \semantics\left(\sentence, \interpretation^{(n)}\right) = 0$.
It also has some degree of intervenability, because changing the knowledge, i.e. changing the sentence \sentence to a new sentence $\psi$, changes the weights $w_n$.
If $q_{\viparams}$ assigns sufficient probability mass to the support of the posterior $p^{\semantics}_{\params}(\interpretation \mid \psi)$, the SNIS estimate will adapt to the intervened setting.
The success of SNIS can be measured by the effective sample size (ESS)~\cite{kong1992note} that gives an actionable measurement of the consistency of the variational approximation (\autoref{app:ess}).

\subsubsection{Exchangeable random variables characterise posteriors that generalise}
\label{sec:generalisation}


Relational generalisation (Property~\ref{prop:relational}) is used to roughly describe the ability of a model to remain a capable predictor when the number of variables changes.
It is often implicitly assumed to hold for statistical models.
However, generalisation is not inherent to all statistical models.
The mismatch between the expected behaviour and practical behaviour of statistical models has been attributed to not explicitly incorporating ones' expectations in the model~\citep{mccullagh2002statistical}.
It begs the following question.
\begin{quote}
    \qqemph{How to construct statistical models that generalise relationally?}
\end{quote}
We answer this question by connecting generalisation to the notion of exchangeability that, in turn, provides functional characterisations of distributions with generalisation capabilities through foundational results from probability theory.

Relational generalisation of statistical models is formalised by the notion of extension.
Intuitively, extension means that there is a potentially infinite sequence of random variables
$
    (X_n)_{n \in \mathbb{N}}
$
that we want our model to generalise to by only observing finite subsequences
$
    (X_{i_1}, \dots, X_{i_k})
$
for $k \in \mathbb{N}$ and $i_1,\dots, i_k \in \mathbb{N}$.
In other words, we want to extend smaller distributions $p(X_{i_1}, \dots, X_{i_k})$ to an arbitrarily large distribution $p(X_1, X_2, \dots)$ that is consistent with each smaller $p(X_{i_1}, \dots, X_{i_k})$.
For example, we might only have data on paths in a $12\times 12$ grid and would like to learn a model that can also predict paths in $30\times 30$ grids.
Formally, an extension can be obtained by the Kolmogorov extension theorem~\cite{kolmogorov1933grundbegriffe} and a sufficient condition for extension is that the sequence
$
    (X_1, X_2, \dots)
$
is exchangeable.
That is, the sequence is invariant to finite permutation.

\begin{definition}[Exchangeable random variables]
\label{def:exchangeability}
    A sequence $(X_n)_{n \in \mathbb{N}}$ of random variables is called exchangeable if, for any permutation $\pi$ of $\mathbb{N}$ that only moves a finite number of elements,
    it holds that
    $
        p(X_1, X_2, \dots) = p(X_{\pi(1)}, X_{\pi(2)}, \dots).
    $
\end{definition}

The distributions of infinite exchangeable sequences satisfy a range of representation theorems~\citep{hewitt1955symmetric} initialised by~\citet{de1937prevision}, i.e. they are mixtures of conditionally \iid distributions.

\begin{theorem}[Exchangeability representation theorem~\cite{de1937prevision,hewitt1955symmetric}]
    \label{thm:exchangeability}
    If
    $
        (X_n)_{n \in \mathbb{N}}
    $
    is an infinite exchangeable sequence of random variables, then there is a distribution $p(\boldsymbol{\theta})$ such that for all
    $k \in \mathbb{N}$ and all distinct $i_1, \dots, i_k \in \mathbb{N}$ it holds that
    \begin{align}
        p(X_{i_1}, \dots, X_{i_k})
        =
        \int
        \prod_{j=1}^k p(X_{i_j} \mid \boldsymbol{\theta})
        p(\boldsymbol{\theta})
        \diff\boldsymbol{\theta}.
    \end{align}
\end{theorem}

The theorem makes the requirements for a statistical model to exhibit infinite relational generalisation quite practical.
Any distribution aiming to generalise from a finite to an infinite number of variables must be an integral mixture of conditionally \iid distributions.
That is, there is an underlying \qq{mixing distribution} $p(\boldsymbol{\theta})$ that captures the dependencies between the variables.
Such mixtures are straightforward to incorporate in variational distributions as even a mean-field approximation is a (one-component) mixture.
Our experiments utilise additive mixtures where the mixing distribution $p(\viparams)$ is a neural network~\cite{dos2024probabilistic}.
Exploring other mixtures~\cite{hinton2002training, vergari2021compositional,loconte2024subtractive, mackay1992practical} is left for future work.

Perhaps demanding infinite generalisation is too strong and it suffices to generalise to a finite upper limit $n$ of variables from observing only at most $k$.
This finite generalisation can be operationalised by considering finite exchangeable sequences of random variables and their representation theorems.
More details on how to operationalise finite generalisation in neural variational approximations are provided in \autoref{app:finite-generalisation} as we do not directly use it in our experiments.

Connected efforts in equivariant neural networks and statistical relational AI do not cover our questions.
Equivariant neural networks have been thoroughly connected to probabilistic symmetries~\cite{bloem2020probabilistic} by considering theoretical functional forms that are invariant to a group action.
However, they do not link symmetries to generalisation and it is not clear how to operationalise their functional forms into neurally parametrised distributions that generalise.
Generalisation has been studied in the context of statistical relational AI~\cite{de2016statistical} by considering projective families of distributions~\citep{jaeger2020complete,weitkamper2023projective}, which are closely linked to exchangeable distributions.
This study focuses on statistical \emph{relational} models and their generalisation properties~\cite{chen2024understanding}, while we use established results from statistics in terms of representation to find general statistical models that generalise.

\begin{remark}[A note on lifted inference]
    Exploiting symmetries such as exchangeability is at the core of lifted inference~\cite{van2021introduction}.
    Symmetries lead to factorised functional forms that in turn facilitate more efficient inference~\cite{niepert2012markov, niepert2014tractability,poole2003first}.
    Our discussion on the connection between extendability and exchangeability (Theorem~\ref{thm:exchangeability}) shows that these functional forms also lead to generalisation.
\end{remark}

\subsection{Consistent and generalising variational approximations with \ours}

The solutions to the three problems~\ref{challenge1},~\ref{challenge2} and~\ref{challenge3} result in a three-step algorithm dubbed \ours (de Finetti NeuroSymbolic inference) given in Algorithm~\ref{algo:ours}.
\ours applies BBVI with relaxed semantics and recovers constraint consistency with SNIS.
The approximations can be exchangeable to facilitate generalisation to arbitrarily many variables.

\begin{algorithm}
    \caption{\ours for hard constraints with exchangeability}\label{algo:ours}
    \begin{algorithmic}[1] 
        \Require \textbf{(exchangeable)} $q_{\viparams}(\interpretation)$ (Theorem~\ref{thm:exchangeability}), prior $p_{\params}(\interpretation)$ and \textbf{sparse} likelihood $\semantics(\sentence, \interpretation)$
        \Ensure approximation $q_{\viparams}^{\ast}$ of posterior $p_{\params}^{\semantics}(\interpretation \mid \sentence)$ consistent with $\sentence$
        

        \State $\semantics_{r} \gets \Call{InductiveRelaxation}{\semantics}$ \Comment{Step 1: relax the exact likelihood (\autoref{app:relaxations})}
        
        \State $q_{\viparams}^+ \gets \Call{BBVI}{q_{\viparams}, p_{\params}, \semantics_{r}}$ \Comment{Step 2: train $q$ on the relaxation with BBVI}

        \State $q_{\viparams}^{\ast} \gets \Call{SNIS}{q_{\viparams}^+, p_{\params}, \semantics}$ \Comment{Step 3: enforce consistency with SNIS (Section~\ref{sec:consistency-intervenability})}

        \State \Return $q_{\viparams}^{\ast}$
    \end{algorithmic}
\end{algorithm}

\section{Related work}
\label{sec:related}


\ours can be related to past efforts in applying variational inference to statistical relational models~\citep{de2016statistical}.
For instance, the idea of using exchangeable distributions through Theorem~\ref{thm:exchangeability} appears in lifted relational variational inference (LRVI)~\citep{choi2012lifted} or lifted hybrid variational inference~\citep{chen2021lifted}.
However, both approaches only work on (relational) Markov random fields~\citep{geman1984stochastic} that have dense potential functions, while \ours explicitly focuses on consistency with sparse constraints (Section~\ref{sec:challenges}).
Moreover, they are not integrated with deep learning;
only statistical models on structured data are considered, not deep probabilistic models where constraints are defined on unstructured data.
Deep and universal probabilistic programming~\citep{bingham2019pyro} relies heavily on programmable variational inference methods~\citep{le2017inference,cusumano2019gen}, yet these fail to provide consistent approximations in highly-structured, discrete domains.


Scaling neurosymbolic inference has received attention in recent years from two main perspectives; exact inference in approximate models, or approximate inference\textbf{} in exact models.
Exact inference scales by restricting to a less expressive language, e.g. probabilistic inference over a structured probabilistic circuit (PC)~\citep{vergari2021compositional} or over linear arithmetic expressions (PLIA$_t$).
PLIA$_t$ applies the fast Fourier transform for efficient computation of the probability of one linear expression.
Generally, these methods rely on an available approximation of the intended model, which might not always exist, while \ours applies to any problem with a known constraint $\sentence$.
Moreover, there are theoretical questions surrounding the expressive efficiency of tractable approximate models~\cite{leland2026hardness}. 
Parametrised tractable models can none the less be an interesting choice of variational family $q_{\viparams}$ for \ours.

Approximate inference for the exact model can be approached from a more logical, statistical or neural point of view.
A-NeSI learns a neural surrogate of the satisfaction probability $p^{\semantics}_{\params}(\sentence)$ by generating a large dataset of synthetic interpretation distributions $p(\interpretation)$.
Once a differentiable surrogate is learned, which becomes harder as the complexity of the constraint increases, it is used to optimise the neurally parametrised distribution $p_{\params}(\interpretation)$.
\ours avoids expensive surrogate learning through approximate Bayesian inference with a relaxed target.
More recent work on neural approximations goes beyond the common independence assumption in neurosymbolic AI by adapting expressive masked diffusion models to the neurosymbolic setting (NeSyDM).
NeSyDMs optimise a variational lower bound with respect to the masking process while the diffusion model targets maximum likelihood.
Instead, \ours{’} variational approximation directly targets the posterior.
Additionally, A-NeSI and NeSyDM do not provide guarantees of constraint satisfaction and can not generalise from smaller to larger domains.
From a statistical point of view, I-MLE~\cite{niepert2021implicit} proposes a biased gradient estimator to approximately maximise the likelihood $p^{\semantics}_{\params}(\sentence)$.
The estimator assumes a MAP solver is available and that the input to the symbolic problem is continuous 
.
These assumptions make the application of I-MLE to many symbolic problems challenging, as many rely on discrete inputs where continuous relaxations are unavailable (Visual sudoku).
Even if a continuous relaxation exists (Warcraft path planning), the output solution is then also a continuous approximation of the true underlying discrete solution.
\ours is generally applicable to symbolic problems with both continuous and discrete inputs and does not require a MAP solver.
Finally, logical approximations can focus on searching for the $k$-best solutions and learn to maximise their probability (Scallop and DPLA$^\ast$)~\cite{li2023scallop,manhaeve2021approximate} instead of maximising the likelihood of all possible solutions.
This approximation can reduce theoretical complexity from $\# P$-hard to $NP$-hard at the cost of top-$k$ bias while still scaling poorly.
Instead of only using solutions, which are hard to find, \ours samples both valid and invalid interpretations that are scored with a relaxed likelihood to guide the approximation to satisfying interpretations.

\section{Experiments}
\label{sec:experiments}

Our experiments aim to answer three empirical questions to show Bayesian inference with \ours can yield meaningful approximations to neurosymbolic posteriors.\footnote{Code is available at \textcolor{celadon_blue}{\url{https://github.com/ML-KULeuven/fins}}}
\begin{enumerate}[label=\textbf{(RQ\arabic*)}, itemsep=0em]
    \item Do our approximations scale to large neurosymbolic problems?
          \label{rq:scaling}
    \item Are our approximations consistent (Property~\ref{prop:consistency})?
          \label{rq:consistency-intervenability}
    \item Do our approximations zero-shot generalise to larger problems (Property~\ref{prop:relational})?
          \label{rq:generalisation}
\end{enumerate}

\subsection{Datasets and setup}

The questions will be answered by considering two challenging neurosymbolic datasets;
visual sudoku puzzles~\cite{augustine2022visual} and Warcraft shortest path planning~\cite{poganvcic2019differentiation}.
More details can be found in \autoref{app:setup}.

\paragraph{Visual Sudoku.}
The goal of the visual sudoku task is to predict whether a given image of a sudoku puzzle with handwritten digits (\autoref{fig:examples}, left) is valid.
The input is an image of a $G\times G$ sudoku puzzle and an interpretation $\interpretation$ consists of the random variables representing the digits in the cells of the sudoku puzzle.
That is, $\interpretation_{ij}$ represents the categorical random variable for the digit in the $i$-th row and $j$-th column of the sudoku puzzle with $G$ possible categories.
Note that the space $\interpretations$ of interpretations has the combinatorial cardinality $G^{G^2}$ showing the difficulty of the problem.
The sentence $\sentence$ encodes the rules of sudoku, i.e. that each row, column and subgrid must contain each digit exactly once.
A solution to the problem should provide a probability of a given image satisfying the rules of sudoku.
As satisfaction is a binary variable, all models are evaluated by thresholding the provided probability at $0.5$ and comparing it to the ground truth labels.
\ours uses a mean-field approximation parametrised by a graph neural network (GNN)~\citep{brody2022attentive}.

\paragraph{Warcraft shortest path planning.}
The aim of the Warcraft shortest path planning task is to take an image of a map from the game Warcraft (\autoref{fig:examples}, right) and predict the shortest path from the top left to the bottom right corners of the map.
Each map has an underlying grid of $G \times G$ tiles that can each have one of five types, e.g. grassland or water.
All $5^{G^2}$ possible assignments to the tiles of the map form the space of interpretations to navigate.
Each assignment is turned into a path by applying Dijkstra's algorithm following the setup of other works~\cite{poganvcic2019differentiation, van2023nesi}, which induces a distribution over paths.
Each path should satisfy the constraint \sentence that it equals the true shortest path.
Here, a solution
is considered correct if the path with highest probability has the same cost as the true shortest path.
A simple neural mixture~\citep{dos2024probabilistic} is used by \ours as variational distribution.



\subsection{\ref{rq:scaling} Scaling learning and reasoning}

We positively answer the question of scalability by evaluating the performance of \ours in terms of accuracy and training time.
Results for visual sudoku are shown in \autoref{tab:sudoku-results} and for Warcraft shortest path planning in \autoref{tab:warcraft-results} comparing to the state-of-the-art methods from the neurosymbolic literature.
In general, \accent{\ours scales well to even the largest instances of both tasks and provides a good trade-off between accuracy and training time}.
A-NeSI performs well in classifying visual sudokus and smaller shortest paths, but fails to provide consistent solutions for larger shortest paths.
It can take more than $15\times$ the time to converge compared to \ours.
Neurosymbolic diffusion models do provide consistently high accuracy, but converge significantly slower than \ours.
In particular, NeSyDMs do not perform well at comparable training times (\autoref{tab:warcraft-results-time}).
Additionally, NeSyDMs have no immediate way of extrapolating what they have learned on smaller grids to larger ones due to their use of expressive diffusion models (Section~\ref{rq:generalisation}).
Other approximations either do not scale (Scallop~\cite{li2023scallop}) or assume that a MAP solver is available (I-MLE~\cite{niepert2021implicit}).
PLIA$_t$ is both fast and accurate on visual sudoku, but requires a linear arithmetic encoding that is not available for Warcraft shortest path.
In contrast, \ours is generally applicable as it does not assume specific encodings or solvers. 

\begin{table}
    \caption{Median accuracy with 25$^{\text{th}}$ and 75$^{\text{th}}$ quantiles and average training time (minutes) for differently sized visual sudoku puzzles taken across 5 independent training runs.
    }
    \centering
    \begin{tabular}{lcccc}

         &
        \multicolumn{2}{c}{$4 \times 4$}
         &
        \multicolumn{2}{c}{$9 \times 9$}
        \\
        \cmidrule(lr){2-3}
        \cmidrule(lr){4-5}
        \textbf{Method}
         & \textbf{Accuracy ($\uparrow$)}
         & \textbf{Time ($\downarrow$)}
         & \textbf{Accuracy ($\uparrow$)}
         & \textbf{Time ($\downarrow$)}
        \\
        \cmidrule(lr){1-1}
        \cmidrule(lr){2-3}
        \cmidrule(lr){4-5}
        Scallop
         & $75.00_{-0.50}^{+0.50}$
         & $\phantom{0}1.52$ min
         & T/O
         & T/O
        \\
        PLIA$_t$
         & $90.50_{-0.50}^{+0.50}$
         & $\phantom{0}0.41$ min
         & $61.00_{-1.00}^{+1.00}$
         & $\phantom{0}2.59$ min
        \\
        A-NeSI
         & $88.50_{-2.50}^{+0.00}$
         & $46.08$ min
         & $59.50_{-2.50}^{+0.50}$
         & $73.33$ min
        \\
        \ours
         & $91.50_{-1.00}^{+0.50}$
         & $\phantom{0}2.39$ min
         & $61.00_{-4.50}^{+1.50}$
         & $26.45$ min
    \end{tabular}
    \label{tab:sudoku-results}
\end{table}

\begin{table}
    \caption{Median accuracy with 25$^{\text{th}}$ and 75$^{\text{th}}$ quantiles and average training time (minutes) for Warcraft shortest path planning taken across 5 independent training runs.}
    \centering
    \begin{tabular}{lcccc}
         &
        \multicolumn{2}{c}{$12 \times 12$}
         &
        \multicolumn{2}{c}{$30 \times 30$}
        \\
        \cmidrule(lr){2-3}
        \cmidrule(lr){4-5}
        \textbf{Method}
         & \textbf{Accuracy ($\uparrow$)}
         & \textbf{Time ($\downarrow$)}
         & \textbf{Accuracy ($\uparrow$)}
         & \textbf{Time ($\downarrow$)}
        \\
        \cmidrule(lr){1-1}
        \cmidrule(lr){2-3}
        \cmidrule(lr){4-5}
        I-MLE
         & $95.30_{-0.00}^{+ 0.40}$
         & $\phantom{0}10.86$ min
         & $95.20_{-\phantom{0}0.00}^{+\phantom{0}0.10}$
         & $\phantom{00}42.94$ min
        \\
        A-NeSI
         & $99.33_{-0.17}^{+0.08} $
         & $436.74$ min 
         & $93.33_{-68.25}^{+\phantom{0}2.58}$
         & $1595.65$ min
        \\
        NeSyDM
         & $99.40_{- 0.20}^{+ 0.10}$
         & $129.96$ min
         & $98.40_{-\phantom{0}0.10}^{+\phantom{0}0.30}$
         & $\phantom{0}183.18$ min
        \\
        \ours
         & $99.70^{+0.20}_{-0.30}$
         & $\phantom{0}33.02$ min
         & $98.60^{+\phantom{0}0.10} _{-\phantom{0}0.40}$
         & $\phantom{00}37.52$ min
        \\
        \cmidrule(lr){1-1}
        \cmidrule(lr){2-3}
        \cmidrule(lr){4-5}
        \ours (Gen.)
         & --
         & --
         & $99.80^{+\phantom{0}0.20}_{-\phantom{0}0.80}$
         & $\phantom{00}33.02$ min
    \end{tabular}
    \label{tab:warcraft-results}
\end{table}

\begin{table}
    \caption{Median accuracy with 25$^{\text{th}}$ and 75$^{\text{th}}$ quantiles at comparable training times (minutes) for Warcraft shortest path planning taken across 5 independent training runs.
    A-NeSI is left out as it does not provide meaningful results within the considered time.
    }
    \centering
    \begin{tabular}{lcccc}
         &
        \multicolumn{2}{c}{$12 \times 12$}
         &
        \multicolumn{2}{c}{$30 \times 30$}
        \\
        \cmidrule(lr){2-3}
        \cmidrule(lr){4-5}
        \textbf{Method}
         & \textbf{Accuracy ($\uparrow$)}
         & \textbf{Time ($\downarrow$)}
         & \textbf{Accuracy ($\uparrow$)}
         & \textbf{Time ($\downarrow$)}
        \\
        \cmidrule(lr){1-1}
        \cmidrule(lr){2-3}
        \cmidrule(lr){4-5}
        I-MLE
         & $95.30_{-0.00}^{+ 0.40}$
         & $10.86$ min
         & $95.20_{-0.00}^{+0.10}$
         & $42.94$ min
        \\
        NeSyDM
         & $\phantom{0}9.60_{-1.60}^{+2.80}$
         & $11.20$ min
         & $\phantom{0}4.50_{-3.90}^{+7.60}$
         & $52.34$ min
        \\
        \ours
         & $98.80^{+0.20}_{-0.30}$
         & $13.69$ min
         & $98.60^{+0.10} _{-0.40}$
         & $37.52$ min
    \end{tabular}
    \label{tab:warcraft-results-time}
\end{table}

\subsection{\ref{rq:consistency-intervenability} Consistency}
\label{subsec:exp-consistency}

Consistency is evaluated by the effective sample size (ESS) of 1000-sample SNIS approximations of the constraint-corrected variational distribution $q_{\viparams}^{\semantics}(\interpretation \mid \sentence) \propto \semantics(\sentence, \interpretation) q_{\viparams}(\interpretation)$ and the true posterior $p_{\params}^{\semantics}(\interpretation \mid \sentence) \propto \semantics(\sentence, \interpretation) p_{\params}(\interpretation)$ with $p_{\params}(\interpretation)$ the approximately uniform prior of an untrained neural network (\autoref{tab:ess}).
Across all settings, the ESS against $q_{\viparams}^{\semantics}(\interpretation \mid \sentence)$ exceeds 685, which confirms that $q_{\viparams}$ 
places most of its mass on constraint-satisfying interpretations 
.
The ESS against the true posterior remains high for visual sudoku at $865.95_{-6.78}^{+3.50}$ and $590.37_{-110.08}^{+38.71}$ for $4\times 4$ and $9 \times 9$, but collapses for Warcraft at $2.25_{-0.09}^{+0.12}$ and $1.54_{-0.10}^{+0.11}$ for $12 \times 12$ and $30 \times 30$, where the deterministic Dijkstra step concentrates mass on a few satisfying paths.

\begin{table}
    \caption{Median ESS over 1000 samples across 5 independent training runs for the two SNIS targets.}
    \centering
    \label{tab:ess}
    \begin{tabular}{lcccc}
        & \multicolumn{2}{c}{Visual sudoku} & \multicolumn{2}{c}{Warcraft} \\
        \cmidrule(lr){2-3} \cmidrule(lr){4-5}
        \textbf{Target} & $4 \times 4$ & $9 \times 9$ & $12 \times 12$ & $30 \times 30$ \\
        \cmidrule(lr){1-1}
        \cmidrule(lr){2-3}
        \cmidrule(lr){4-5}
        $q_{\viparams}^{\semantics}(\interpretation \mid \sentence)$
            & $931.05_{-19.33}^{+13.33}$
            & $851.52_{-\phantom{0}56.96}^{+\phantom{0}32.50}$
            & $952.22_{-6.31}^{+9.12}$
            & $685.04_{-5.69}^{+5.36}$ \\
        $p_{\params}^{\semantics}(\interpretation \mid \sentence)$
            & $865.95_{-\phantom{0}6.78}^{+\phantom{0}3.50}$
            & $590.37_{-110.08}^{+\phantom{0}38.71}$
            & $\phantom{00}2.25_{-0.09}^{+0.12}$
            & $\phantom{00}1.54_{-0.10}^{+0.11}$ \\
    \end{tabular}
\end{table}

\subsection{\ref{rq:generalisation} Generalisation}

Relational generalisation is tested by learning a solution on a $12 \times 12$ Warcraft map and testing it on a larger map.
Our exchangeable variational approximations (\autoref{thm:exchangeability}) directly translate from smaller grids to larger grids by adding as many copies of the same conditionally \iid distribution as there are additional cells.
This translation is done for $5$ models learned on $12 \times 12$ maps and testing them on $30 \times 30$ yields a median accuracy of
$
    99.80_{-0.80}^{+0.20}
$
(\ours (Gen.) in \autoref{tab:warcraft-results})
.
This result confirms that successful generalisation is possible with our approach.
Interestingly, it also indicates that learning exchangeable distributions on smaller examples and generalising to larger examples results in better performance than learning on larger examples directly.
Note that no other method can generalise to larger grids from smaller ones, because they are tied to the size of the grid.


\section{Conclusion, limitations and future work}
\label{sec:conclusion}

The present work argued that a Bayesian perspective on learning and reasoning under uncertainty is beneficial for the development of neurosymbolic AI.
It demonstrated that the adaptation of general-purpose approximate Bayesian inference methods to neurosymbolic problems is feasible and yields results competitive to more specialised, state-of-the-art neurosymbolic AI methods.
The proposed adaptation of variational inference integrates two key properties of neurosymbolic models, consistency and relational generalisation, through the use of statistical estimation methods and by exploiting representation theorems for exchangeable random variables.
Doing so yields a principled approach to approximate distributions conditioned on symbolic knowledge.
A principled approach that, we hope, initialises interest in leveraging deep statistical models for neurosymbolic AI and, conversely, integrating more symbolic, programmable properties into statistical models.

\paragraph{Limitations and future work.}
Some of our choices induce inherent limitations.
First, we focused on two properties (Section~\ref{sec:desiderata}) that we consider essential for neurosymbolic approximations, but we do not include any form of interpretability or explainability that is often associated with symbolic systems.
Second, the choice to use SNIS (Section~\ref{sec:consistency-intervenability}) limits the type of guarantees we can provide for consistency and does not resolve mode collapse (Section~\ref{subsec:exp-consistency}).
Analysing the trade-off between the computational cost and guarantees of more advanced techniques like MCMC or SMC for neurosymbolic problems is an interesting direction for future work.
Third, we have only hinted at a broader operationalisation of generalisation beyond infinite exchangeability (\autoref{app:finite-generalisation}).
A study of relational generalisation could lead to a recipe for programming generalising distributions that can be used in approximate Bayesian inference.
Of particular interest to programmable approximations that generalise are their equally programmable forms of inference and learning aligning with the ideas of universal probabilistic programming~\cite{goodman2008church}.

\section*{Acknowledgements}

This research received funding from the Flemish Government under the ``Flanders Artificial Intelligence Research program''.
It was also supported by the Internal Funds KU Leuven (project PDMT2/25/057)
and is currently supported by a junior postdoctoral fellowship of the Research Foundation - Flanders (FWO) under grant agreement No. 12A6027N.
The authors would also like to sincerely thank Isidoro Tamassia, Jaron Maene, Luc De Raedt and Robin Manhaeve for their valuable feedback and discussions that helped improve the exposition of the paper.

\bibliography{ref}


\appendix

\section{An ELBO for learnable priors and generative neurosymbolic models}
\label{app:full-nelbo}

Neurosymbolic problems observe both symbolic sentences and subsymbolic data.
These subsymbolic data have so far been treated as fixed inputs such that the desired neurosymbolic posterior $p_{\params}^{\semantics}(\interpretation \mid \sentence)$ is only conditional on a sentence \sentence.
However, the subsymbolic data can be modelled as random variables $\vector{X}$ to yield a neurosymbolic posterior $p^{\semantics}_{\params}(\interpretation \mid \sentence, \vector{X})$ explicitly conditioned on both a symbolic sentence \sentence and the subsymbolic data $\vector{X}$.
The addition of subsymbolic observations requires a corresponding likelihood, which will often be a learnable generative model.
Consequently, the task of posterior computation now involves a generative component $p(X \mid \interpretation, \params)$
\begin{align}
    p^{\semantics}(\interpretation, \params \mid \sentence, \vector{X})
    =
    \frac{
        \semantics(\sentence, \interpretation)
        \cdot
        p(X \mid \interpretation, \params)
        \cdot
        p(\interpretation, \params)
    }{
        p(\sentence, X)
    }.
\end{align}
The parameters $\params$ are now explicitly included in the prior and posterior to obtain a valid ELBO when optimising the additional generative component.
If they would only appear as optimisable parameters in $p_{\params}(\vector{X} \mid \interpretation)$, then the evidence $p_{\params}(\sentence, \vector{X})$ would depend on the parameters.
This dependency would then prevent the derivation of an ELBO where the observational evidence is no longer part of the equation.
Adding the parameters $\params$ instead yields an extended negated ELBO
\begin{align}
    \texttt{KL}\left(
        q_{\viparams}(\interpretation, \params)
        \diver
        p(\interpretation, \params)
    \right)
    -
    \blue{
        \Exp{
            q_{\viparams}(\interpretation, \params)
        }{
            \log \semantics(\sentence, \interpretation)
        }
    }
    -
    \red{
        \Exp{
            q_{\viparams}(\interpretation, \params)
        }{
            \log p(\vector{X} \mid \interpretation, \params)
        }
    },
\end{align}
where the \red{additional term} now measures the generative likelihood.
This generative likelihood together with the choice of variational family
$q(\interpretation, \params)$
allows for different generative models to be part of the overall neurosymbolic model.
For instance, a neural encoder as amortised variational distribution $q_{\viparams}(\interpretation,\params \mid \vector{X})$ together with a neural decoder $p(X \mid \interpretation, \params)$ results in a variational autoencoder neurosymbolic model~\citep{misino2022vael,de2023neural}.
Alternatively, implementing $q_{\viparams}(\interpretation,\params \mid \vector{X})$ and $p(\vector{X} \mid \interpretation, \params)$ as forward and reverse diffusion processes would yield a diffusion-based neurosymbolic model~\citep{van2025neurosymbolic}.

Variational inference with an explicit generative component targets a more informative posterior.
The posterior being conditioned on both the symbolic sentence and the subsymbolic data results in an ELBO that lower bounds the joint log probability $\log p(\sentence, \vector{X})$ instead of $\log p(\sentence)$.
This difference manifests in a variational approximation that aims to simultaneously satisfy the symbolic sentence \sentence and be able to reproduce the subsymbolic data $\vector{X}$.
Additionally, posterior inference immediately comes with a generative model that can be used to decode the internal symbolic states.


\section{Asymptotic relaxations of logical languages with Boolean semantics}
\label{app:relaxations}

The inductive semantics of logical languages with Boolean semantics facilitates an inductive relaxation.
The general idea is to simply replace the usual 0 value of atomic statements that evaluate to false with an increasingly small $\varepsilon$ between $0$ and $0.5$.
Moreover, this value $\varepsilon$ can be treated as a random variable to introduce stochastic behaviour into the optimisation process.
This stochasticity can accelerate convergence by avoiding local optima, but is not used further in our results.
Asymptotic convergence to the exact semantics is guaranteed by annealing $\varepsilon$ towards 0 over the course of training.

Assume without loss of generality that the sentence \sentence is in conjunctive normal form (CNF), i.e.
\begin{align}
    \sentence
    \leftrightarrow
    \bigwedge_{i=1}^n
    \bigvee_{j=1}^{m_i} l_{ij},
\end{align}
where each $l_{ij}$ is a literal.
Further, let the Boolean semantic values be $0$ or $1$ representing $\bot$ and $\top$, respectively.
Then, the semantic value of \sentence in an interpretation $\interpretation$ is given by
\begin{align}
    \semantics(
    \sentence,
    \interpretation
    )
    =
    \bigotimes_{i=1}^n
    \bigoplus_{j=1}^{m_i}
    \semantics(
    l_{ij},
    \interpretation
    ),
\end{align}
where $\oplus$ and $\otimes$ are algebraic operations that implement Boolean semantics on $0$ and $1$ values.
For instance, the probabilistic sum
$
    a \oplus b = a + b - ab
$
and product
$
    a \otimes b = ab
$.
More generally, any fuzzy algebraic operations $\oplus$ and $\otimes$ on the unit interval can be used, since they coincide with Boolean semantics for $0$ and $1$ values.
This inductive algebraic semantics can be relaxed by simply replacing $0$ with $0 < \varepsilon < 0.5$ for atomic statements that evaluate to false and use the same $\oplus$ and $\otimes$ for the logical connectives.
That is, the relaxation
\begin{align}
    \semantics_{r}(
    \sentence,
    \interpretation
    ) =
    \bigotimes_{i=1}^n
    \bigoplus_{j=1}^{m_i}
    \semantics_{r}(
    l_{ij},
    \interpretation
    )
\end{align}
with
\begin{align}
    \semantics_{r}(
    l_{ij},
    \interpretation
    ) =
    \begin{cases}
        \varepsilon     & \text{if } \semantics(l_{ij}, \interpretation) = 0 \\
        1 - \varepsilon & \text{if } \semantics(l_{ij}, \interpretation) = 1
    \end{cases}.
\end{align}
It is immediate to see that the limit of $\semantics_r$ for $\varepsilon \to 0$ is equal to $\semantics$.

\section{Effective sample size for approximate neurosymbolic posteriors}
\label{app:ess}

The effective sample size (ESS) is a metric used in statistics to measure how efficient the estimation of an expectation
$
\Exp{p(\vector{X}}{f(\vector{X})}
$
is based on a proposal distribution $q(\vector{X})$.
Intuitively, it measures how many samples of $p$ are obtained when taking a certain number of samples from $q$.
More formally, importance sampling estimation of
$
\Exp{p(\vector{X})}{f(\vector{X})}
$
utilises the importance weights
$
\tilde{w}_{n}
=
\frac{p(\vector{x}^{(n)}}{q(\vector{x}^{(n)}}
$
of samples $\vector{x}^{(n)} \sim q(\vector{X})$
that are then used to define the ESS as
\begin{align}
    \text{ESS}
    =
    \frac{1}{
        \sum_{n=1}^N 
        w_n^2
    },
\end{align}
where now $w_n$ are the normalised weights
\begin{align}
    w_n
    =
    \frac{\tilde{w}_n}{
        \sum_{n = 1}^N
        \tilde{w}_n
    }.
\end{align}
In the context of \ours' SNIS approximations of the neurosymbolic posterior $p_{\params}^{\semantics}(\interpretation \mid \sentence)$, we fill in the unnormalised weights
\begin{align}
    \tilde{w}_n
    =
    \frac{
        \semantics\left(\sentence, \interpretation^{(n)}\right)
        p_{\params}\left(\interpretation^{(n)}\right)
    }{
        q_{\viparams}\left(\interpretation^{(n)}\right)
    },
\end{align}
in case one wants to be consistent with both the prior $p_{\params}$ and the sentence \sentence.
In practical applications, consistency with background knowledge \sentence usually has priority.
Consequently, one can instead target the distribution $q_{\viparams}^{\semantics}(\interpretation \mid \sentence) \propto \semantics(\sentence, \interpretation) q_{\viparams}(\interpretation)$ with unnormalised weights being equal to only the semantics $\tilde{w}_n = \semantics\left(\sentence, \interpretation^{(n)}\right)$.

\section{Finite generalisation through exchangeability and orthogonal invariance}
\label{app:finite-generalisation}

Demanding generalisation to an arbitrary number of variables is a strong requirement and perhaps it is sufficient to generalise up to an upper limit $n$ of variables from observing only at most $k$ variables.
In that case, representation theorems for finite exchangeable sequences of random variables are of interest.
A long line of research dating back to~\citet{kendall1967finite} and continued over the subsequent decades~\citep{de1969sulla,diaconis1977finite,diaconis1980finite} clarified the landscape of finite generalisation through exchangeability and its generalisation of orthogonal invariance~\cite{diaconis1987dozen}.
If the variables of the sequence have a finite domain, then~\citet{diaconis1980finite} give a precise characterisation based on previous works~\citep{kendall1967finite,de1969sulla,diaconis1977finite};
any finite exchangeable sequence of $n$ variables with domain size $d$ is governed by a \qq{mixture of urns}, i.e. a mixture of draws without replacement from a collection of $n$ objects with $d$ types.


\begin{theorem}[Finite exchangeability representation theorem~\cite{diaconis1980finite}]
    \label{thm:finite_exchangeability}
    If $(X_1, \dots, X_n)$ is a finite sequence of exchangeable random variables taking values in a finite alphabet $\mathcal{A} = \{1, 2, \dots, c\}$, then there exists a probability distribution $p(\vector{u})$ over the set of all possible urn compositions $\mathcal{U}_n = \{ \vector{u} \in \mathbb{N}^c \mid \sum_{j=1}^c u_j = n \}$ such that the joint probability of a subsequence $\boldsymbol{x} = (x_1, \dots, x_k)$ for any integer $k \leq n$ is
    $$
        p(\boldsymbol{x})
        =
        \sum_{\vector{u} \in \mathcal{U}_n} H_{n,k,\vector{u}}(\boldsymbol{x}) p(\vector{u}),
    $$
    where $H_{n,k,\vector{u}}(\boldsymbol{x})$ is the probability of drawing the ordered sequence $\boldsymbol{x}$ without replacement from an urn of size $n$ with composition $\vector{u}$.
    That is, it is the multivariate hypergeometric distribution
    $$
        H_{n,k,\vector{u}}(\boldsymbol{x}) = \binom{n}{k}^{-1} \binom{k}{\boldsymbol{c}(\boldsymbol{x})}^{-1} \prod_{j=1}^c \binom{u_j}{c_j(\boldsymbol{x})},
    $$
    where $c_j(\boldsymbol{x})$ is the number of times category $j$ appears in the subsequence $\boldsymbol{x}$ and $\boldsymbol{c}(\boldsymbol{x}) = (c_1(\boldsymbol{x}), \dots, c_c(\boldsymbol{x}))$ is the vector of these counts.
    $H_{n,k,\vector{u}}(\boldsymbol{x}) = 0$ if any required count exceeds the urn inventory ($c_j(\boldsymbol{x}) > u_j$).
\end{theorem}

Note how the representation theorem explicitly separates the sequence distribution into a distribution $p(\vector{u})$ over urn compositions and a conditional sampling mechanism $H_{n,k,\vector{u}}$ that draws $k$ elements from an urn of size $n$ \emph{without replacement}.
In a deep learning context, this sampling mechanism $H$ can be directly parametrised using recent advances in differentiable top-$k$ sampling~\citep{kool2019stochastic,ahmed2023simple}.
By coupling these sampling algorithms with a neural network that parametrises the distribution $p(\vector{u})$, a fully differentiable architecture for finite exchangeable distributions is obtained.
For instance, a neural network can output the parameters of a Dirichlet distribution to parametrise $p(\vector{u})$.
Interestingly, this mathematical link between discrete urn models and differentiable top-$k$ sampling provides a theoretical foundation for applying top-$k$ parametrisations to achieve generalisation up to $n$ variables.


If the variable domains are infinite, then exchangeability alone does not lead to a reasonable characterisation.
Instead, replacing exchangeability (Definition~\ref{def:exchangeability}) with orthogonal invariance, i.e. invariance to not just permutations, but also rotations and reflections, does give a useful characterisation~\citep{diaconis1987dozen}.

\begin{definition}[Orthogonally invariant random variables]
\label{def:orthogonal_invariance}
    A sequence $(X_n)_{n \in \mathbb{N}}$ of continuous random variables is called orthogonally invariant if, for any integer $k \ge 1$ and any orthogonal matrix $Q \in \mathcal{O}(k)$, it holds that
    $$
        p(x_1, \dots, x_k) = p(y_1, \dots, y_k),
    $$
    where $(y_1, \dots, y_k)^\top = Q (x_1, \dots, x_k)^\top$.
\end{definition}

If we take a finite sequence of $n$ orthogonal invariant \emph{continuous} variables, then its distribution is a mixture of distributions over spheres in $\mathbb{R}^n$ where the mixture parameter is the radius of the sphere.

\begin{theorem}[Finite orthogonal representation theorem~\cite{diaconis1987dozen}]
    \label{thm:finite_orthogonal}
    If $(X_1, \dots, X_n)$ is a finite sequence of $n\in\mathbb{N}$ orthogonally invariant continuous random variables, then there exists a probability measure $\lambda$ on $[0, \infty)$ governing the total radius $R_n = \sqrt{\sum_{i=1}^n X_i^2}$ such that for any $k < n$ it holds that
    $$
        p(x_1, \dots, x_k) = \int_0^\infty Q_{n,k,r}(\boldsymbol{x}) \diff\lambda(r),
    $$
    where $Q_{n,k,r}$ is the $k$-dimensional marginal density of a uniform distribution on the $n$-dimensional sphere of radius $r$. This density is
    $$
        Q_{n,k,r}(\boldsymbol{x})
        \propto
        \left( 1 - \frac{\|\boldsymbol{x}\|^2}{r^2} \right)^{\frac{n-k-2}{2}},
    $$
    for $\|\boldsymbol{x}\|^2 < r^2$
    and $Q_{n,k,r}(\boldsymbol{x}) = 0$ for $\|\boldsymbol{x}\|^2 \ge r^2$.
\end{theorem}

A practical neural parametrisation of an orthogonal invariant continuous distribution over $n$ variables $X_i$, i.e. a mixture of distributions on $n$-dimensional spheres, is straightforward to implement.
First, use a neural network to parametrise a distribution over radii $r \in [0, \infty)$.
For instance, by parametrising the rate parameter $\lambda$ of an exponential distribution.
Second, drawing samples from the joint orthogonal invariant
$p(X_1, \dots, X_n)$,
requires drawing samples from uniform distributions over $n$-dimensional spheres.
Such spherical samples can be obtained by simply sampling $\vector{Z}^{(i)} \sim \mathcal{N}(0, \vector{I}_n)$ and normalizing to the unit sphere, i.e. setting
\begin{align}
    \vector{X}^{(i)}
    =
    \frac{
    \vector{Z}^{(i)}
    }{\sqrt{\sum_{j=1}^n (Z_j^{(i)})^2}}.
\end{align}
These samples are uniformly distributed over the $n$-dimensional unit sphere because standard normal Gaussians are themselves spherically symmetric.
To now get samples uniformly distributed over an $n$-dimensional sphere of radius $r$ it suffices to multiply $\vector{X}^{(i)}$ by $r$.
Third, samples from only $k < n$ observed variables can be obtained by discarding the last $n-k$ coordinates of $\vector{X}^{(i)}$.
In other words, if we observe $k$ variables, then the samples $\vector{X}_{1:k}^{(i)}$ can be used for learning.
Importantly, the above procedure is fully reparametrisable as we only multiply with the sphere radius $r$ sampled from a reparametrisable distribution.

\section{Details on experimental setup and additional results}
\label{app:setup}

\begin{figure}
    \centering
    {\hfill
    \includegraphics[width=0.2\linewidth]{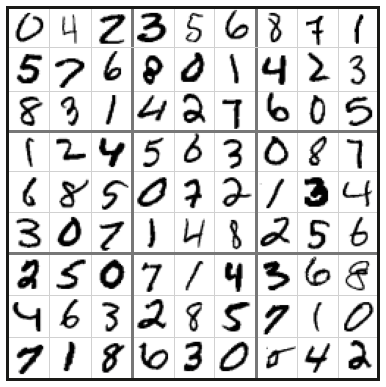}
    \hfill
    \includegraphics[width=0.2\linewidth]{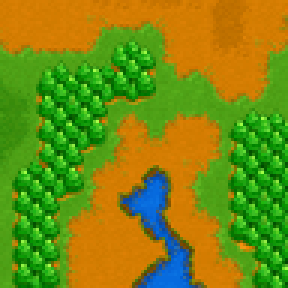}
    \hfill
    }
    \caption{Left: an example visual sudoku that should be predicted as valid. Right: an example warcraft map on which the shortest path from top left to bottom right moves around the trees.}
    \label{fig:examples}
\end{figure}

All methods used the AdamW~\citep{loshchilov2019decoupled} optimiser with a learning rate of $0.001$ unless specifically stated otherwise.
All reported accuracies and timings are based on an optimal model selected with the highest accuracy on a hold-out validation set.
Examples from both datasets can be seen in Figure~\ref{fig:examples}.
Finally, \ours and all other baselines had access to the same computational resources;
two AMD EPYC 9334 32-Core Processors with 
256 GiB of RAM and
two Nvidia L40S GPUs with 48 GiB of VRAM each.
Overall compute time for single training runs are provided in Tables~\ref{tab:sudoku-results} and~\ref{tab:warcraft-results}.
While we did not conduct large-scale hyperparameter optimisation, we estimate that our exploratory experiments and running of multiple seeds took approximately 250 GPU hours, not taking into account running of baselines.
Reproducing only \ours' results on similar hardware should take around 25 GPU hours.

\subsection{Visual sudoku}


\paragraph{Baseline setup and hyperparameters.}
The three baselines were run with optimised parameters using their original architectures.
Scallop and PLIA$_t$ used their respective optimal parameters as identified in previous works~\citep{de2024fast} using a grid search.
Specifically, Scallop ran for 100 epochs using $k=6$ for the $4\times4$ sudoku puzzles.
It did not manage to compile successfully on $9\times 9$ puzzles even with $k=1$.
PLIA$_t$ ran for 150 and 1000 epochs on $4\times 4$ and $9\times 9$ puzzles.
A-NeSI was run with its optimal parameters as reported in the original publication~\citep{van2023nesi}.

\paragraph{\ours setup and hyperparameters.}
\ours aims to exploit expressive variational distributions $q_{\viparams}$ to approximate the neurosymbolic posterior $p_{\params}^{\semantics}(\interpretation \mid \sentence)$ where $p_{\params}(\interpretation)$ is close to uniform as it is an untrained neural network.
Here, the variational distribution $q_{\viparams}$ is a Graph Attention Network (GAT)~\citep{brody2022attentive}.
The GAT-GNN is applied on a grid-shaped graph where the nodes represent cells of the sudoku puzzle with edges between adjacent cells along the cardinal directions.
The embedding of each node is the LeNet convolutional embedding and the attention part of the GAT-GNN consists of 3 ($4\times 4$) or 9 ($9\times 9)$ layers of width 128.
Each processed node embedding is then classified by a LeNet head into one of the $G$ possible digits to parametrise a mean-field approximation that factorises over grid cells.
The row, column and box constraints are implemented using the same binary encoding of PLIA$_t$, which are then conjoined together to form the complete sudoku constraint.
In terms of hyperparameters, \ours ran consistently well with the same learning rate of $0.001$ for AdamW with a weight decay of $0.0001$.
While a range of different weights for the KL divergence term in Equation~\ref{eq:nelbo} were tested, the default value of $1.0$ proved reliable for both sizes of visual sudoku puzzles.
A maximum training time of $100$ epochs and $500$ epochs was given for $4\times 4$ and $9\times 9$ puzzles within which the model with highest validation accuracy was selected.
Training utilised $1000$ ($4\times 4$) and $10 000$ ($9\times 9)$ samples for Monte Carlo and RLOO~\citep{kool2019buy} estimates, and a batch size of $5$.
Finally, norm-based gradient clipping was applied with a threshold of $0.30$ and a fixed value of $\varepsilon = 10^{-12}$ was used in our relaxations.


\subsection{Warcraft path planning}

\paragraph{Baseline setup and hyperparameters.}
Each of the baselines are provided with their own implementation as well as optimised hyperparameters.
We refer to the respective works for more details as we directly used these for our comparisons.

\paragraph{\ours setup.}
The variational approximation consisted of a shallow probabilistic neural circuit~\citep{dos2024probabilistic} constructed as follows.
A small MLP with sequential hidden sizes of 32 and 16 was used to model 5 mixture components $p_i(c)$ predicting the probabilities of a cell $c$ (8 width by 8 height by 3 colour channels) being one of the 5 possible classes.
Another such MLP then also predicted the 5 mixture weights $\alpha_i(c)$ from the cell $c$.
The mixture distribution 
$
p(c)
=
\sum_{i = 1}^5 \alpha_i(c) \cdot p_i(c)
$
was then applied on each cell of an input map independently to predict the total distribution over cell types of the entire map.
Next, this distribution is sampled 20 times and a GPU-based implementation of Dijkstra's algorithm~\citep{dijkstra1959note} is applied to each of the 20 samples to result in 20 sampled paths in the form of a $G\times G$ matrix filled with zeroes for tiles where the paths do not go and ones otherwise.
These sampled paths are then compared to the true path by comparing each tile value of the samples with the tile value of the true shortest path.
The final constraint consists of a conjunction across all tiles.

\paragraph{\ours hyperparameters.}
Our setup uses the AdamW optimiser with a learning rate of $0.01$ for both map sizes together with a weight decay of $0.005$ ($12\times 12$) and $0.0005$ ($30\times 30$).
Training was given $5$ epochs with a batch size of $50$ on both map sizes.
The best model within this training time was chosen based on a held-out validation set, as per usual.
The norm-based gradient clipping was again applied with a threshold of $0.30$ and a fixed value of $\varepsilon = 10^{-12}$ was used for the relaxed semantics on $12\times 12$ maps.
For $30\times 30$ maps, we use $\varepsilon = 10^{-36}$, where $\varepsilon$ was selected on the validation set from $\{10^{-12}, 10^{-24}, 10^{-36}\}$.




\end{document}